\relax
\documentclass[letterpaper]{article}
\usepackage{aaai2027}
\nocopyright
\usepackage[hyphens]{url}
\usepackage{graphicx}
\usepackage{natbib}
\usepackage{caption}
\usepackage{booktabs}
\usepackage{multirow}
\usepackage{array}
\usepackage{amsmath,amssymb}
\usepackage{xcolor}
\newcommand{\TBD}[1]{\textcolor{red}{\textbf{TBD}}}

\title{When the Crop View Becomes Privileged:\\Length-Routed Teachers for High-Resolution Visual Self-Distillation}
\author{
    Jongmok Kim\textsuperscript{\rm 1,2},
    Junmo Koo\textsuperscript{\rm 2},
    Haemoon Kim\textsuperscript{\rm 1},
    Taehee Kim\textsuperscript{\rm 1},
    Nojun Kwak\textsuperscript{\rm 2}
}
\affiliations{
    \textsuperscript{\rm 1}Hanwha Systems, Republic of Korea\\
    \textsuperscript{\rm 2}Seoul National University, Republic of Korea\\
    \{win98man1, ijunjjang, haemoon1205, cltkim775\}@gmail.com, nojunk@snu.ac.kr
}

\begin{document}
\maketitle

\begin{abstract}
On-policy self-distillation (OPSD) trains a vision-language model (VLM) without rewards, by letting the same model
score the student's rollouts token by token from a privileged view of the input. For high-resolution images, a crop
of the queried region is a natural privileged view because it removes distracting surroundings, but we hypothesize
that it also removes the spatial context some questions need. Consistent with this, we find that a crop teacher on
every prompt raises accuracy on questions about one target but lowers it on HR-Bench's cross-instance questions. We
therefore choose the teacher's view per prompt by the student's rollout length. \emph{Length routing} sends the 35\%
of prompts per batch with the shortest mean rollout to the crop teacher and the rest to the full-image teacher, with
no extra forward passes or labels beyond the existing boxes. On Qwen3.5-2B/4B/9B, it outperforms both full-image and
crop-only training on the 8-benchmark average ($+2.2$ / $+1.5$ / $+1.1$ over full-image) as well as the public S2VOPD
and Vision-OPD checkpoints. In training, long rollouts refer more often to regions outside the crop, and the crop
teacher scores these references much lower than the full-image teacher does. Rollout length thus tells, at no extra
cost, where the crop teacher can be trusted, and on 4B routing by it outperforms random selection and every other
selection rule we tested.
\end{abstract}

\begin{figure*}[t]
\centering
\includegraphics[width=\textwidth]{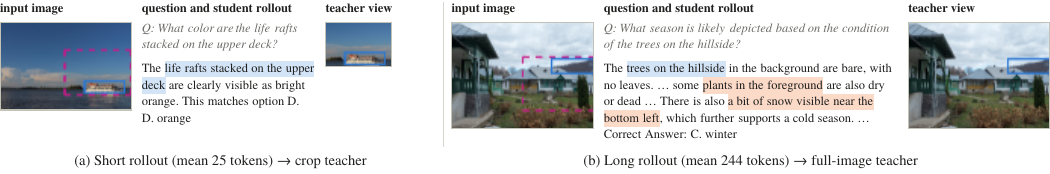}
\caption{Length routing on two training prompts (Qwen3.5-4B). The rollout in (a) stays on the target, while the
rollout in (b) also mentions plants and snow below the crop window. Blue marks the ground-truth box and phrases about
the target, and orange marks phrases about regions outside the crop window (dashed magenta). The overlays are for
illustration only.}
\label{fig:overview}
\end{figure*}

\section{Introduction}
Vision-language models (VLMs) still struggle with high-resolution images, where an answer can hinge on the fine
details of a small object or on its spatial relation to the rest of the scene \citep{vstar,hrbench,mmerealworld}.
One reward-free way to train VLMs on such questions is on-policy self-distillation (OPSD). The student writes a
response, and the same model, given a privileged view of the input, scores each of its tokens as the teacher
\citep{gkd,opsd,lupi}.

Training data for such questions often include a box around the queried region, which makes a crop of that region
a natural privileged view for OPSD. The crop cuts out distracting surroundings, and the same model answers more
accurately from it than from the full image. Recent work therefore distills a crop-conditioned teacher into the
full-image student \citep{visionopd,basopd,ead,pvd,opdv}. This suits questions about the details of a small object,
but questions about its relation to the rest of the scene need the context the crop removes \citep{ead}. The problem
is sharper in OPSD, where the teacher scores the student's own rollouts. The student writes them while looking at the
whole image, so a crop teacher must score what they say about regions it cannot see. We therefore hypothesize that a crop teacher on every prompt helps on questions about one target but hurts on those
that need the rest of the scene.

In our experiments, a crop teacher on every prompt indeed raises accuracy on questions about one target but lowers
it on the cross-instance questions of HR-Bench, at all three scales we train. Instead of fixing the teacher's view for all prompts, we
choose it per prompt, by the student's rollout length (Figure~\ref{fig:overview}). Short rollouts tend to describe only the target,
whereas long ones also describe regions outside the crop. \emph{Length routing} gives the teacher the
crop for the 35\% of prompts per batch with the shortest mean rollout, and the full image, as in S2VOPD
\citep{s2vopd}, for the rest. The
lengths are already computed in training, so the rule needs no extra forward passes.

On Qwen3.5-2B/4B/9B, length routing has the highest 8-benchmark average of the three teacher setups (full-image only, crop only, and
length routing), $+2.2$ /
$+1.5$ / $+1.1$ over the full-image teacher alone (no crop). At 4B and 9B, it also outperforms the public S2VOPD
and Vision-OPD checkpoints. Beyond the average, length routing softens the trade-off between the two fixed views. At every scale,
it is more accurate than the full-image teacher alone on questions about one target, and more accurate than the crop
teacher on every prompt on questions that relate several regions. On 4B, it
outperforms random selection at the same crop ratio, as well as selection by the student's correctness, question
type, or token-level visual attention to the crop window. Prompts with shorter rollouts tend to be easier, but routing the prompts the student already
solves to the crop teacher does not reproduce the gain.

Training rollouts show why rollout length works as a routing signal. Relative to how often they mention the target,
long rollouts mention regions outside the crop about three times as often as short ones. This holds under both a
spatial rule and a VLM judge, and for almost every question type and difficulty level. On words about regions outside
the crop, the crop teacher gives much lower scores than the full-image teacher. On words about the inside of the crop,
this difference is much smaller. Rollout length is thus a cheap way to tell how far the crop teacher can be trusted.

\section{Related Work}
\paragraph{Privileged self-distillation.} On-policy distillation trains a student on its own samples with
token-level feedback from a teacher \citep{gkd}, and OPSD makes the teacher the model itself, given privileged
context \citep{opsd}. For VLMs, that context has been a box-marked image \citep{ioupd}, 3D cues \citep{gpd}, the
clean image against a degraded student view \citep{s2vopd}, and a crop of the queried region
\citep{visionopd,ead,pvd,opdv}. A crop teacher moves what the model sees in a crop into the full-image
model, as region-to-image distillation does \citep{zoombench}. The model then needs no zoom at test time, unlike
search-and-zoom methods \citep{vstar,visualprobe}.

\paragraph{Selective supervision.} On-policy distillation for VLMs has supervised selected tokens and trajectories
\citep{vaopd} and steered gradients toward visual grounding \citep{dopd}. RL pipelines likewise filter prompts by their rollouts \citep{dapo}. GPD chooses which 3D cues the teacher sees based on the question \citep{gpd}. Concurrently, BAS-OPD applies crop-teacher distillation to selected rollouts and leaves the rest undistilled \citep{basopd}. Length routing instead chooses what the teacher sees, the
crop or the full image, by the student's rollout length, and it distills every rollout.

\begin{table*}[t]
\centering\footnotesize
\setlength{\tabcolsep}{3.2pt}
\begin{tabular}{@{}ll cccccccc ccc|c@{}}
\toprule
 & & \multicolumn{8}{c}{Benchmark} & \multicolumn{3}{c}{Group} & \\
\cmidrule(lr){3-10}\cmidrule(lr){11-13}
Qwen3.5 & Method & VP & Zoom & V* & HR-4K & HR-8K & Tree & MME & MME-CN & Local & Rel. & Gen. & ALL \\
\midrule
\multirow{4}{*}{2B}
 & Base & 39.22 & 48.40 & 75.92 & 77.00 & 77.12 & 41.98 & 66.50 & 53.03 & 65.30 & 61.14 & 59.77 & 59.90 \\
\cmidrule(l){2-14}
 & No crop ($s{=}0$) & 47.19 & 52.90 & 85.86 & \textbf{78.62} & \textbf{78.62} & 44.94 & \textbf{69.54} & 60.33 & 72.36 & 62.21 & 64.94 & 64.75 \\
 & Crop only ($s{=}1$) & \textbf{49.90} & \textbf{57.63} & 91.62 & 77.38 & 77.38 & 46.67 & 68.34 & 61.11 & \textbf{75.05} & 63.13 & 64.72 & 66.25 \\
 & \textbf{Length routing} & 46.41 & 55.98 & \textbf{92.15} & 77.75 & 77.50 & \textbf{50.12} & 69.24 & \textbf{66.50} & 74.28 & \textbf{65.38} & \textbf{67.87} & \textbf{66.96} \\
\midrule
\multirow{6}{*}{4B}
 & Base & 41.55 & 51.24 & 82.20 & 85.38 & 80.00 & 53.33 & 59.41 & 61.55 & 70.52 & 70.08 & 60.48 & 64.33 \\
 & S2VOPD (public) & 50.48 & 56.57 & 87.96 & 86.00 & 83.75 & 53.09 & 75.03 & 71.91 & 74.88 & 71.75 & 73.47 & 70.60 \\
 & Vision-OPD (public) & 51.26 & 62.13 & 89.53 & 82.88 & 79.88 & 49.38 & 74.26 & 70.46 & 76.40 & 66.76 & 72.36 & 69.97 \\
\cmidrule(l){2-14}
 & No crop ($s{=}0$) & 49.51 & 55.86 & 89.01 & 86.12 & 84.12 & 57.78 & \textbf{76.31} & \textbf{72.18} & 75.97 & 72.89 & \textbf{74.25} & 71.36 \\
 & Crop only ($s{=}1$) & \textbf{52.23} & 59.64 & \textbf{93.19} & 82.50 & 81.38 & 52.84 & 73.56 & 70.59 & 76.57 & 69.67 & 72.08 & 70.74 \\
 & \textbf{Length routing} & 51.07 & \textbf{60.24} & 92.15 & \textbf{88.25} & \textbf{84.62} & \textbf{58.77} & 76.17 & 71.73 & \textbf{77.48} & \textbf{75.24} & 73.95 & \textbf{72.87} \\
\midrule
\multirow{6}{*}{9B}
 & Base & 42.91 & 56.21 & 89.01 & 85.62 & 83.00 & 50.86 & 72.39 & 67.87 & 72.46 & 72.47 & 70.13 & 68.48 \\
 & S2VOPD (public) & 51.07 & 57.28 & 90.05 & 84.88 & 83.75 & 55.06 & 76.39 & 73.35 & 76.08 & 72.32 & 74.87 & 71.48 \\
 & Vision-OPD (public) & 55.73 & 64.85 & 90.05 & 87.62 & 85.50 & 48.15 & 73.26 & 70.44 & 77.89 & 70.45 & 71.85 & 71.95 \\
\cmidrule(l){2-14}
 & No crop ($s{=}0$) & 52.82 & 59.53 & 89.01 & \textbf{87.12} & 83.88 & \textbf{57.78} & 76.81 & 73.43 & 77.32 & \textbf{73.35} & 75.12 & 72.55 \\
 & Crop only ($s{=}1$) & \textbf{56.70} & 62.49 & 90.58 & 85.75 & 84.50 & 53.83 & 75.43 & 70.56 & 79.06 & 70.06 & 73.00 & 72.48 \\
 & \textbf{Length routing} & 55.34 & \textbf{63.08} & \textbf{92.67} & 85.88 & \textbf{84.75} & 56.79 & \textbf{76.97} & \textbf{73.74} & \textbf{79.70} & 72.78 & \textbf{75.35} & \textbf{73.65} \\
\bottomrule
\end{tabular}
\caption{Main results. Group columns average sub-task accuracies (see Benchmarks), and ALL averages the eight
benchmarks. Bold marks the best of our three teacher setups.}
\label{tab:main}
\end{table*}

\section{Method}
\paragraph{Preliminaries.} Our baseline, S2VOPD \citep{s2vopd}, creates the teacher--student gap by degrading the student's
image rather than by giving the teacher extra information. For each training prompt,
the student rolls out $n{=}8$ answers on a degraded image (downscale by $U(0.3,0.6)$, Gaussian noise with
$p{=}0.5$). An EMA teacher (rate 0.05) scores every student token on the clean original image, and the student
minimizes the top-100 Jensen--Shannon divergence ($\alpha{=}0.5$) to the teacher.

\paragraph{Length routing.} We give the same teacher a second view, a window of half the image width and height
that contains the ground-truth box, without upscaling. Its position is drawn uniformly, once per prompt, among those
that contain the box; for boxes too large for it (7\%), we use the smallest window of the image's aspect ratio
that does. We call the teacher with this view the \emph{crop} teacher and the S2VOPD teacher the
\emph{full-image} teacher.

Each prompt is assigned one teacher view, which scores all of its $n$ rollouts. The crop ratio $s$ is the fraction
of prompts per batch sent to the crop teacher, so $s{=}0$ is S2VOPD and $s{=}1$ always uses the crop. For prompt
$i$ with rollout lengths $\ell_{i1},\dots,\ell_{in}$ (tokens), let $\bar\ell_i=\frac1n\sum_j \ell_{ij}$. Within
each batch of $B$ prompts, the $\lceil sB\rceil$ prompts with the smallest $\bar\ell_i$ go to the crop teacher and
the rest to the full-image teacher (Figure~\ref{fig:overview}). The lengths are already computed, so the rule adds no
forward passes. We use $s{=}0.35$, which gives the highest 8-benchmark average in a 4B
sweep on the benchmarks we report (Figure~\ref{fig:sweep}), and keep it at 2B and 9B without retuning.

The crop also requires a change to the training questions. They were generated from the box region, so a phrase
such as ``on the left of the image'' refers to that region and means something else in the full image or in our crop.
We automatically remove such phrases from 10\% of the questions with a regular-expression rule, keeping
object-relative ones (e.g., ``behind the person''), and use the same questions for every run.

\section{Experiments}
\paragraph{Benchmarks.} We evaluate on V* \citep{vstar}, VisualProbe \citep{visualprobe}, ZoomBench
\citep{zoombench}, HR-Bench 4K/8K \citep{hrbench}, MME-RealWorld EN/CN \citep{mmerealworld}, and
TreeBench \citep{treebench}. Answers are judged by Qwen2.5-72B-Instruct, and ALL averages the eight benchmark scores. To see what the crop teacher helps and hurts, we split items by the sub-task labels the
benchmarks ship with, without labeling any ourselves. \textbf{Local} items ask about one target: V* direct
attributes, HR-Bench single-instance, TreeBench perception, and all of VisualProbe and ZoomBench. \textbf{Relational}
items relate two or more targets or regions: V* relative position, HR-Bench cross-instance, and TreeBench reasoning.
MME-RealWorld is labeled by domain, not by the number of targets, so it stays whole as
\textbf{General}. A group score is the unweighted mean of the accuracies of its member subsets.

\paragraph{Implementation details.} We train Qwen3.5-2B/4B/9B \citep{qwen35} on Vision-OPD-6K \citep{visionopd},
6,241 multiple-choice questions with ground-truth boxes, as in the comparison with prior methods in S2VOPD
\citep{s2vopd}. Each run takes 65 steps of 96 prompts (one epoch) with learning rate $2{\times}10^{-6}$ (10 warm-up steps) and rollouts of up to 1,024 tokens on four H200 GPUs. Rollouts are sampled at temperature 1, and evaluation uses greedy
decoding with up to 4,096 tokens. Every run,
including no crop and crop only, uses the same code, hyperparameters, and seed (42). No crop ($s{=}0$) is our run of the S2VOPD recipe. The public S2VOPD and Vision-OPD checkpoints were trained by
their authors without our question cleanup; we only re-evaluate them in our harness, as a reference.

\paragraph{Main results.} Table~\ref{tab:main} compares length routing with the base model, the public checkpoints,
and our no-crop and crop-only runs. Compared with no crop ($s{=}0$), crop only ($s{=}1$) raises Local at all three
scales ($+2.7$ / $+0.6$ / $+1.7$ at 2B / 4B / 9B). It lowers HR-Bench cross, the largest relational subset ($-2.8$ /
$-6.0$ / $-3.6$), as well as General ($-0.2$ / $-2.2$ / $-2.1$). The Relational group falls at 4B and 9B ($-3.2$ /
$-3.3$) but rises by $0.9$ at 2B, all from V* relative position (76 items). Crop only thus trades HR-Bench
cross-instance accuracy for Local accuracy, as hypothesized.

We compare length routing with the S2VOPD baseline (no crop) at 2B / 4B / 9B unless noted. Length routing has the
highest ALL of the three teacher setups at every scale, $+2.2$ / $+1.5$ / $+1.1$ over no crop and $+0.7$ / $+2.1$ /
$+1.2$ over crop only. It is also above the public S2VOPD ($+2.3$ / $+2.2$) and Vision-OPD ($+2.9$ / $+1.7$)
checkpoints at 4B and 9B. By group, length routing keeps the Local gain of the crop ($+1.9$ / $+1.5$ / $+2.4$) and is
above crop only on Relational at every scale ($+2.3$ / $+5.6$ / $+2.7$). Over no crop, its Relational rises at 2B and
4B ($+3.2$ / $+2.4$) but not at 9B ($-0.6$). By benchmark, length routing gains most on V* ($+6.3$ / $+3.1$ /
$+3.7$) and ZoomBench ($+3.1$ / $+4.4$ / $+3.6$), where crop only also gains.

\begin{figure}[t]
\centering
\includegraphics[width=.85\columnwidth]{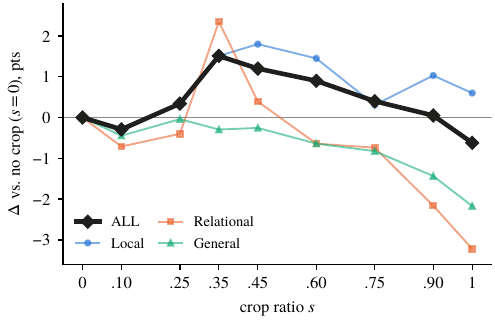}
\caption{Crop ratio $s$ from 0 to 1 (4B). Each point is a separate run, scored by benchmark group and overall (ALL).}
\label{fig:sweep}
\end{figure}

\paragraph{Effect of crop ratio.} Figure~\ref{fig:sweep} sweeps $s$ with length routing on 4B. Raising $s$ sends
prompts to the crop teacher in order of mean rollout length, shortest first, so the sweep shows how the effect of the
crop changes as prompts with longer rollouts are added. ALL rises from 71.4 at $s{=}0$ to 72.9 at $s{=}.35$ and falls
to 70.7 at $s{=}1$. The groups explain this peak. Local gains most once the shortest third to half of the prompts
use the crop ($+1.5$ to $+1.8$ at $s{=}.35$--$.45$) and gains no further beyond that. Relational instead declines
steadily as prompts with longer rollouts enter the crop group, from $+2.4$ at $s{=}.35$ to $-3.2$ at $s{=}1$, and General declines with it, from $-0.3$ to $-2.2$. In this
sweep, the crop's benefit is reached with short-rollout prompts, while its cost grows with long ones, which refer more
often to regions outside the crop (see Analysis). The chosen ratio, $s{=}.35$, is the point with both the Local
gain and the highest Relational.

\paragraph{Ablation on selection rules.} Table~\ref{tab:ablation} compares length routing on 4B with other ways
of choosing what the crop teacher scores, at a crop ratio near .35. Hard and Easy send the prompts the student
mostly fails (${\le}2$ of 8 correct) or mostly solves (${\ge}5$ of 8). Question type sends questions about a color or
about written text, attributes of the target itself, to the crop teacher. Visual attention works per token, sending a
token when the full-image teacher attends more densely inside the window than outside. Random picks prompts at the
same ratio without any criterion, so it uses both views without choosing between them. Random raises ALL from 71.4 to
72.1, and choosing by rollout length raises it to 72.9. All rules raise Local over no crop (76.2--77.6 vs.\ 76.0), but they differ on Relational,
which is 72.9 for no crop. Question type (73.7) and length routing (75.2) raise Relational, while Random, Hard, Easy,
and Visual attention leave it below no crop (71.5--72.6). Prompts with shorter rollouts are also easier, yet sending the easy ones to the crop does not reproduce the gain. Two variants of length routing test its design choices, and both reach a Relational of 73.9, against 75.2.
Per rollout routes single rollouts instead of whole prompts, sending a rollout when it is correct and shorter than the
batch's 80th-percentile length. Absolute keeps routing whole prompts but replaces the per-batch rank with a fixed cut,
sending prompts whose 75th-percentile rollout length is under 112 tokens.

\begin{table}[t]
\centering\small
\setlength{\tabcolsep}{3pt}
\begin{tabular}{@{}lcccc|c@{}}
\toprule
Selection rule & $s$ & Local & Rel. & Gen. & ALL \\
\midrule
No crop ($s{=}0$) & 0 & 75.97 & 72.89 & \textbf{74.25} & 71.36 \\
Random & .35 & 77.25 & 72.62 & 73.81 & 72.09 \\
Hard ($\le$2/8 correct) & .45 & 76.23 & 71.48 & 73.17 & 71.25 \\
Easy ($\ge$5/8 correct) & .37 & 77.50 & 72.50 & 73.91 & 72.19 \\
Question type (color/text) & .35 & 77.61 & 73.73 & 74.06 & 72.69 \\
Visual attention to window & -- & 77.41 & 71.51 & 73.18 & 71.95 \\
\midrule
Per rollout: correct \& $<$ q80 & .35 & \textbf{77.64} & 73.90 & 73.92 & 72.54 \\
Absolute: q75 length $<$ 112 & .33 & 76.64 & 73.88 & 74.00 & 72.13 \\
\textbf{Length routing (batch rank)} & .35 & 77.48 & \textbf{75.24} & 73.95 & \textbf{72.87} \\
\bottomrule
\end{tabular}
\caption{Selection rules on Qwen3.5-4B. $s$ is the crop ratio.}
\label{tab:ablation}
\end{table}

\section{Analysis}
We examine the 4B length-routing run to see what its rollouts refer to and how the two teacher views score them.

\begin{table}[t]
\centering\footnotesize
\setlength{\tabcolsep}{6pt}
\begin{tabular}{@{}lrcc@{}}
\toprule
Length & Tok. & Rule (8 rollouts) & Judge (1 rollout) \\
\midrule
Q1 & 55 & .19 & .11 \\
Q2 & 92 & .26 & .14 \\
Q3 & 125 & .31 & .19 \\
Q4 & 176 & .33 & .23 \\
Q5 & 335 & .61 & .30 \\
\bottomrule
\end{tabular}
\caption{Outside-to-target ratio, the number of references to regions outside the crop window per reference to the
target. The 6,171 training prompts of the 4B length-routing run are split into quintiles by mean rollout length.}
\label{tab:regions}
\end{table}

\paragraph{References outside the crop.} We compare how often rollouts refer outside the crop
window per reference to the target. We label each reference as the target, elsewhere in the window, or outside it,
with two measures. A spatial \emph{rule} finds phrases that name a part of the image frame, such as ``top-right
corner of the image'', and maps each to cells of a $3{\times}3$ grid. The phrase refers to the target if its cells
contain the center of the ground-truth box, and to a region outside the crop if the window covers less than half of
them. A visual \emph{judge}, Qwen3-VL-32B-Instruct, sees the image with the box and window drawn on it and labels
every part of the image the rollout refers to. The spatial rule reads all 8 rollouts of each of 6,171 prompts, the judge one
per prompt, after dropping 20 judge outputs that do not parse. On the 713 spans both mark, they agree on 72\%.
Table~\ref{tab:regions} reports both measures by quintile of mean rollout length. Under both, the outside-to-target
ratio rises about threefold from the shortest quintile to the longest. Figure~\ref{fig:overview}(b) shows a long rollout
that names the target and then regions outside the crop.

Because crop-routed prompts are also easier and more often ask about color, the rise in the outside-to-target ratio
might come from difficulty or question type rather than from rollout length. We therefore divide the prompts into 18
groups, six question types times three levels of difficulty, where difficulty is the number of correct rollouts out of
8. Within each group, we split the prompts into a shorter half and a longer half by mean rollout length and compute
the outside-to-target ratio of each half. The longer half has the higher outside-to-target ratio in 16 of the 18
groups under the spatial rule and in 17 under the judge, so the rise holds even among prompts of the same type and
difficulty.

\paragraph{Teacher scores by region.} We teacher-force the same judged rollouts through the base Qwen3.5-4B, once
with the full image and once with the crop, and group the tokens by the judge's labels. On tokens that refer outside
the window, switching to the crop lowers the mean log-probability by .40, against .12 on tokens that refer to
regions inside the window. The crop teacher cannot see regions outside the window, so its scores on references to
those regions cannot reflect what the image shows. Long rollouts contain the most references to regions outside
the window, so under OPSD it is safer to send prompts with long rollouts to the full-image teacher.

\section{Conclusion}
We studied a crop of the queried region as the teacher's privileged view in OPSD for high-resolution images. Used on
every prompt, the crop teacher raises accuracy on questions about one target but lowers it on HR-Bench's
cross-instance questions. We therefore proposed length routing, which chooses the teacher's view per prompt by the
student's rollout length, a free proxy for how much a rollout says beyond the target. This method gives the best
8-benchmark average of the three teacher setups at every scale. Long rollouts refer more often to regions outside the
crop, where the crop teacher scores the student much lower than the full-image teacher does. Rollout length thus tells
when the crop view should be the teacher's privileged view.

\section*{Acknowledgments}
The researchers at SNU were supported by the Korean Government through grants from IITP (RS-2021-II211343 and
RS-2025-25442338), NRF (RS-2026-25500579) and NIPA (RS-2026-25621677).

\bibliography{refs}

\end{document}